\documentclass[runningheads]{llncs}
\usepackage[T1]{fontenc}
\usepackage{float}
\usepackage{url}
\usepackage{graphicx}
\usepackage{amsmath}
\graphicspath{{figures/}}
\usepackage{subcaption}
\usepackage{comment}
\usepackage{booktabs}
\usepackage{multirow}
\usepackage{makecell}
\usepackage[skip=8pt]{caption}
\usepackage{adjustbox}
 \usepackage{array}
\usepackage{paralist}
\newcommand{\ms}[2]{#1{\footnotesize$\,\pm\,$#2}}
\newcommand{\msb}[2]{\textbf{#1}{\footnotesize$\,\pm\,$\textbf{#2}}}

\begin{document}

\title{Learning from Incomplete Keyword Metadata: Image Tagging for Historical Photo Archives}
% \title{Automatic Tag Generation for Historical Photographs: Model Comparison and Positive-Unlabelled Fine-Tuning}
% \titlerunning{Automatic Tag Generation for Historical Photographs}
\titlerunning{Learning from Incomplete Keyword Metadata}
\author{Omkar~Gavali\inst{1}\orcidID{0009-0003-4735-6469} \and
Ratan~Sebastian\inst{2,3}\orcidID{0000-0002-8034-3382}  \and
Anett~Hoppe\inst{1,4,2}\orcidID{0000-0002-1452-9509} \and
Ralph~Ewerth\inst{1,4,2,3}\orcidID{0000-0003-0918-6297}}

\date{September 2026}
\authorrunning{O. Gavali et al.}
\institute{Philipps-Universit\"at Marburg, Germany\\
\and
TIB -- Leibniz Information Centre for Science and Technology, Hannover, Germany\\
 \and
L3S Research Center, Leibniz University Hannover, Germany \and
Hessian Center for Artificial Intelligence (hessian.AI), Marburg/Darmstadt, Germany}
\maketitle
\begin{abstract}
%Historical photo archives are often tagged with domain-specific keywords that allow experts to retrieve images using the terminology of their field.
In historical photo archives, images are often tagged with domain-specific keywords that allow experts to retrieve images using the terminology of their field.
However, the metadata in these archives is sometimes inaccurate and incomplete.
Automated tag generation with computer vision models can extend keyword coverage across a collection and thereby improve keyword-based retrieval.
%Because
These keywords are typically domain-specific, and models often need to be fine-tuned on the archive's existing annotations.
However, since these annotations are incomplete, treating unannotated concepts as negatives during fine-tuning penalises correct predictions of concepts that are present but unannotated, which could lead to models learning incorrect absences of concepts.
In this paper, we investigate state-of-the-art models for multi-label visual concept prediction.
% for automatic tag generation.
We suggest fine-tuning of such models using a positive-unlabelled (PU) loss that accounts for missing labels. % by evaluating state-of-the-art models on three benchmark historic photographic collections.
We first evaluate how well off-the-shelf models representing different model categories (RAM++, SigLIP2, Qwen3-VL) transfer to historical imagery, whose visual domain and vocabulary differ from those of modern benchmarks.
We then compare naive fine-tuning with fine-tuning using a positive-unlabelled (PU) loss that accounts for missing labels.
Our results on three historic benchmarking photo collections show that PU fine-tuning outperforms naive fine-tuning, supporting more reliable metadata generation for historical photo archives.

\end{abstract}

\section{Introduction}

One way of searching historical photo archives %are searched
can be realised through the keywords in the metadata: domain-specific subject terms that let experts retrieve images using the terminology of their field.
These keywords are typically incomplete. Some images carry none, and most carry only some of the concepts they depict~\cite{Kanehira_2016_CVPR}.
For example, a photograph of an outdoor cooking scene might be annotated with ``cooking'' and ``pot'', but not with ``fire'' or ``plate'', although both are visible.
Keyword-based search can be more accurate than zero-shot search using vision-language models, e.g. using the CLIP model~\cite{pmlr-v139-radford21a}, but an image cannot be found through a keyword it lacks~\cite{late2024image}.
Adding keywords by hand does not scale: annotating historical images often requires domain experts~\cite{kim2024object}, and manual annotation is time-consuming at the scale of an archive~\cite{Liao_2021_CVPR}.

Automatic image tagging could extend keyword coverage across a collection~\cite{Zhang_2024_CVPR}. 
Current tagging models, however, are trained on contemporary colour photographs and a modern general purpose vocabulary~\cite{kim2024object}. Historical photographs differ visually, and archival keywords differ from the tags these models produce.
A model can be fine-tuned on the archive's existing keywords to produce its vocabulary, but these labels are the same incomplete metadata. 
Naive fine-tuning treats every unannotated concept as absent, which penalises correct predictions of depicted but unannotated concepts and teaches the model to suppress exactly the keywords the archive is missing. Positive-unlabelled (PU) learning instead treats unannotated concepts as unknown rather than negative~\cite{elkan2008pu,cole2021single}.

In this paper, we suggest fine-tuning of models for visual concept prediction for historical photos using a positive-unlabelled (PU) loss that accounts for missing labels. 
First, we measure how well off-the-shelf models transfer to historical archives. 
We compare three models that represent different approaches to tagging (a dedicated tagging model~\cite{10.1145/3746027.3755316}, a contrastive image-text model~\cite{tschannen2025siglip2multilingualvisionlanguage}, and a generative vision-language model~\cite{qwen3vl}) on three historical photo archives. Because the only ground truth is the incomplete metadata, we use semantic matching to credit predictions that name an archival concept in different words~\cite{snaebjarnarson2025taxonomy,xiao2023cpack}. 
We then compare naive fine-tuning with fine-tuning using a PU loss: self-paced loss correction~\cite{zhang2021simple}.
Our study focuses on two research questions:\\
\textbf{RQ1:} How well do the three model categories tag historical archives zero-shot?\\
\textbf{RQ2:} Does a PU loss improve fine-tuning on incomplete archival keywords?

We present the following contributions: \begin{inparaenum}[(1)]
\item a comparison of three zero-shot tagging models on three historical photo archives, showing that no single model is best on every archive and that all are worse at tagging than a model fine-tuned on the archive's own keywords, and
\item we suggest PU fine-tuning
%comparison of naive and PU fine-tuning
on each archive's own keywords, showing that the PU loss improves on naive fine-tuning on all three archives and for two different image encoders.
\end{inparaenum}

Section~\ref{sec:related} reviews related work. Section~\ref{sec:method} defines the task and describes the zero-shot models and the fine-tuning approach. Section~\ref{sec:setup-results} describes the experimental setup and reports the results, and Section~\ref{sec:conclusion} concludes the paper.

\section{Related Work}
\label{sec:related}
We review computer vision for historical archives, automatic image tagging (RQ1), and fine-tuning with missing labels (RQ2).

\paragraph{Computer vision for historical archives}
Computer vision has been applied to historical archives for preprocessing (e.g., image extraction from newspapers, cropping, rotation, and near-duplicate detection~\cite{10.1007/978-3-031-41734-4_1}), metadata extraction (e.g., image captioning~\cite{10.1007/978-3-031-91572-7_17} and object detection~\cite{Wang_2023_CVPR}), and image retrieval~\cite{10.1145/3631129}. Each type of material presents its own challenges, such as fine-grained analysis of art collections~\cite{10.1145/3474085.3478564} or degradation and printing artefacts in digitised newspapers~\cite{10.1093/llc/fqy085}.

\paragraph{Methods for automatic image tagging}
Automatic image tagging assigns multiple concepts to an image. Image-text representation models such as CLIP~\cite{pmlr-v139-radford21a} and SigLIP2~\cite{tschannen2025siglip2multilingualvisionlanguage} rank candidate tags by embedding similarity. Dedicated tagging models, from Tag2Text~\cite{ICLR2024_19924dfc} to RAM~\cite{Zhang_2024_CVPR} and RAM++~\cite{10.1145/3746027.3755316}, are trained to output tags directly. Generative vision-language models (VLMs) produce free-form text, and achieve higher recall than dedicated taggers but lower precision~\cite{xie2026multimodallargelanguagemodels}. All three have been trained and evaluated on contemporary images, and how well they transfer to historical photographs is open.

\paragraph{Fine-tuning with missing labels}
Positive-unlabelled (PU) learning trains classifiers on data in which only some positives are labelled and the remaining examples are unlabelled rather than negative~\cite{elkan2008pu}. In multi-label image classification, missing labels appear as false negatives~\cite{Kanehira_2016_CVPR,cole2021single}. The common ``assume negative'' (\texttt{an}) baseline treats every unobserved label as negative and performs worse than losses that account for missing labels when only one positive label per image is observed~\cite{cole2021single}. Such losses include the Hill loss, which down-weights likely false negatives, and self-paced loss correction (SPLC), which treats confidently predicted missing labels as positives~\cite{zhang2021simple}. To our knowledge, these methods have not been applied to historical photo archives.

\section{Method}
\label{sec:method}
This section defines the task, the zero-shot tagging approaches we compare, and how we fine-tune under missing labels.

\paragraph{Task definition.}
Given an image $x$, a model outputs a set of textual tags $T(x)$ describing the visual content. The ground truth $Y(x)$ is the set of concept keywords in the image's metadata, from the archive's vocabulary $V$. Because this metadata is incomplete, $Y(x)$ is only a subset of the depicted concepts, so a correct tag missing from $Y(x)$ cannot be told apart from a wrong one.

\paragraph{Zero-shot tagging.}
We compare one model from each category in Section~\ref{sec:related}.
(1)~An \emph{image-text representation model} embeds the image and every concept in $V$ in a shared space and returns the $k$ concepts most similar to the image, so its tags are always drawn from $V$.
(2)~A \emph{image tagging model} predicts tags from its own open-set tag vocabulary.
(3)~A \emph{generative VLM} is prompted to list up to $k$ keywords, so its tags are free-form text.

\paragraph{Fine-tuning with missing labels.}
We fine-tune the image encoders of the image-text representation model and the dedicated tagging model. We train each encoder with a multi-label classification head that outputs a sigmoid score for each concept in $V$, and take the $k$ highest-scoring concepts as $T(x)$. We compare the assume-negative baseline (\texttt{an}), trained with binary cross-entropy, with SPLC (\texttt{splc})~\cite{zhang2021simple}.
Results for other missing-label losses, including the Hill loss, are in the accompanying repository.\footnote{\url{https://anonymous.4open.science/r/incomplete-keywords-tagging-09BE/}}

\section{Experimental Setup and Results}
\label{sec:setup-results}
This section describes the datasets, models, and evaluation protocol~(Section~\ref{sec:exp-setup}), then compares the zero-shot and fine-tuned models~(Section~\ref{sec:results}).

\subsection{Experimental Setup}
\label{sec:exp-setup}

\paragraph{Datasets.}
%\emph{GermanColonial}~\cite{ubfrankfurt_bildsammlung} contains photographs from German colonial contexts held at the University Library Frankfurt, mostly of landscapes, settlements, people, and animals (37,843 images, 3,005 concepts, 3.0 keywords per image). 
\emph{GermanColonial}~\cite{ubfrankfurt_bildsammlung} (University Library Frankfurt) contains photographs from German colonial contexts, mostly of landscapes, settlements, people, and animals (37,843 images, 3,005 concepts, mean: 3.0 keywords per image). 
We crop the mounted photographs and correct their rotation.
\emph{Sagarra}~\cite{sagarra2024} contains historical photographs by the Catalan photographer Josep Maria Sagarra (6,252 images, 418 concepts, 2.6 per image).
\emph{FAIR Photos}~\cite{vanwissen2024} is a Dutch press-photo archive (17,929 images, 214 concepts, 1.1 per image).
Sagarra and FAIR Photos are annotated with Getty AAT concepts, whose English labels we use as ground truth, and are used without preprocessing.

\paragraph{Zero-shot models.}
For image-text representation, we use \textit{SigLIP2 So400m}~\cite{tschannen2025siglip2multilingualvisionlanguage} (\texttt{google/siglip2-so400m-patch14-384}), embedding each archival concept with the prompt ``This is a photo of \{concept\}.'' and keeping the top $k=10$ concepts.
For dedicated image tagging, we use \textit{RAM++}~\cite{10.1145/3746027.3755316} with its released Swin-Large checkpoint (\texttt{ram\_plus\_swin\_large\_14m}), using its built-in tag list of 4,585 tags and default thresholds.
For generative VLMs, we use \textit{Qwen3-VL-8B-Instruct}~\cite{qwen3vl} with greedy decoding, prompted for up to $k=10$ English tags.

\paragraph{Fine-tuning.}
We fine-tune the SigLIP2-base vision encoder (\texttt{google/siglip2-\allowbreak base-\allowbreak patch16-224}) and the Swin-L image encoder of RAM++ with LoRA (rank 16, $\alpha=32$, dropout 0.05, applied to the attention and MLP projections) and a linear head on the pooled output over the full concept vocabulary of each archive, and predict the top $k=10$ concepts. We train with AdamW (learning rate $10^{-4}$, batch size 32 for SigLIP2 and 24 for RAM++).
For \texttt{splc}, we use the default hyperparameters of the public SPLC implementation~\cite{zhang2021simple}: confidence threshold 0.6, applied from the second epoch, focal parameter $\gamma=2$, and margin 1.
We use 5-fold cross-validation with random folds and a fixed seed. For each fold, we train on the other four, holding out 10\% for early stopping on validation loss (patience 3, at most 15 epochs). We report the mean and standard deviation across folds and evaluate the zero-shot models on the same folds.

\paragraph{Metrics.}
A ground-truth concept counts as correctly predicted if at least one predicted tag matches it. An \emph{exact} match requires identical strings, ignoring case and surrounding whitespace. A \emph{semantic} match requires a cosine similarity of at least 0.80 between the two strings, embedded with the BAAI General Embedding model (BGE, \texttt{BAAI/bge-large-en-v1.5})~\cite{xiao2023cpack}.
\emph{Concept recall} is the fraction of an archive's keyword assignments that are predicted correctly. It is the standard micro-averaged recall of multi-label classification. 
\emph{Image hit rate} is the fraction of images with at least one keyword predicted correctly. It shows whether a model's correct keywords are spread across many images or concentrated on a few.
\emph{Vocabulary coverage} is the fraction of distinct concepts predicted correctly for at least one image. It shows whether a model's correct keywords span the archive's vocabulary or concentrate on a few frequent concepts.
\begin{table}[t]
  \centering
  \normalsize
  \renewcommand{\arraystretch}{1.0}
  \setlength{\tabcolsep}{4pt}
  \begin{adjustbox}{max width=\textwidth}
  \begin{tabular}{@{}lllcccccc@{}}
    \toprule
    & & & \multicolumn{2}{c}{Concept recall (\%)}
    & \multicolumn{2}{c}{Image hit rate (\%)}
    & \multicolumn{2}{c}{Vocabulary coverage (\%)} \\
    \cmidrule(lr){4-5} \cmidrule(lr){6-7} \cmidrule(lr){8-9}
    Archive & Model & Loss & Exact & + BGE & Exact & + BGE & Exact & + BGE \\
    \midrule
    \multicolumn{9}{c}{\textit{Zero-shot}} \\
    \midrule
    % GermanColonial: verified against outputs/{pu,ramplus,siglip2_so400m,qwen3vl}/testset/evaluation_kfold.json
    \multirow{3}{*}{GermanColonial}
      & RAM++    & & \ms{12.31}{0.16} & \ms{24.89}{0.18} & \ms{31.56}{0.43} & \ms{53.19}{0.61} & \ms{11.16}{0.39} & \ms{24.44}{0.58} \\
      & SigLIP2  & & \ms{8.39}{0.27}  & \ms{15.15}{0.40} & \ms{22.93}{0.71} & \ms{38.05}{0.83} & \ms{23.27}{0.41} & \ms{32.92}{0.46} \\
      & Qwen3-VL & & \ms{6.82}{0.18}  & \ms{22.38}{0.43} & \ms{18.48}{0.49} & \ms{47.00}{0.76} & \ms{12.17}{0.50} & \ms{32.14}{0.12} \\
    \cmidrule(l){2-9}
    % Sagarra and FAIR Photos: from visual_concept_detection_v2/README.md; evaluation JSONs not yet checked (on cluster)
    \multirow{3}{*}{Sagarra}
      & RAM++    & & \ms{2.28}{0.21}  & \ms{22.58}{0.43} & \ms{5.42}{0.67}  & \ms{47.95}{1.09} & \ms{2.57}{0.85}  & \ms{33.99}{1.76} \\
      & SigLIP2  & & \ms{36.77}{0.83} & \ms{39.56}{0.76} & \ms{69.58}{1.65} & \ms{72.07}{1.48} & \ms{59.35}{3.68} & \ms{62.47}{2.99} \\
      & Qwen3-VL & & \ms{3.47}{0.21}  & \ms{29.41}{0.84} & \ms{8.21}{0.39}  & \ms{58.32}{1.75} & \ms{14.24}{0.60} & \ms{51.20}{1.14} \\
    \cmidrule(l){2-9}
    \multirow{3}{*}{FAIR Photos}
      & RAM++    & & \ms{2.85}{0.29}  & \ms{19.74}{0.87} & \ms{3.01}{0.31}  & \ms{20.63}{0.88} & \ms{10.69}{2.36} & \ms{33.86}{2.55} \\
      & SigLIP2  & & \ms{65.21}{0.57} & \ms{65.64}{0.62} & \ms{67.66}{0.81} & \ms{68.07}{0.86} & \ms{78.93}{2.86} & \ms{80.43}{3.09} \\
      & Qwen3-VL & & \ms{5.62}{0.40}  & \ms{27.42}{0.50} & \ms{5.91}{0.38}  & \ms{28.72}{0.65} & \ms{16.14}{2.25} & \ms{44.11}{1.15} \\
    \midrule
    \multicolumn{9}{c}{\textit{Fine-tuned}} \\
    \midrule
    \multirow{4}{*}{GermanColonial}
      & \multirow{2}{*}{SigLIP2} & \texttt{an} & \ms{46.29}{0.78} & \ms{49.87}{0.75} & \ms{77.32}{0.74} & \ms{80.25}{0.54} & \ms{27.48}{0.92} & \ms{32.13}{0.77} \\
      &  & \texttt{splc} & \ms{51.79}{1.23} & \ms{55.43}{1.31} & \ms{81.60}{0.84} & \ms{84.23}{0.72} & \ms{38.69}{5.00} & \ms{42.90}{4.78} \\
    \cmidrule(l){2-9}
      & \multirow{2}{*}{RAM++} & \texttt{an} & \ms{63.69}{0.38} & \ms{66.85}{0.25} & \ms{89.85}{0.24} & \ms{91.45}{0.23} & \ms{54.11}{1.08} & \ms{58.46}{1.01} \\
      &  & \texttt{splc} & \msb{65.66}{0.50} & \msb{68.86}{0.50} & \msb{90.54}{0.25} & \msb{92.04}{0.19} & \msb{60.45}{1.13} & \msb{64.37}{0.82} \\
    \cmidrule(l){2-9}
    \multirow{4}{*}{Sagarra}
      & \multirow{2}{*}{SigLIP2} & \texttt{an} & \ms{76.23}{0.44} & \ms{77.36}{0.51} & \ms{93.44}{0.65} & \ms{93.99}{0.52} & \ms{46.53}{3.86} & \ms{49.28}{4.15} \\
      &  & \texttt{splc} & \ms{80.88}{0.44} & \ms{81.78}{0.37} & \ms{94.98}{0.49} & \ms{95.38}{0.50} & \ms{59.49}{2.77} & \ms{62.38}{2.59} \\
    \cmidrule(l){2-9}
      & \multirow{2}{*}{RAM++} & \texttt{an} & \ms{82.30}{0.28} & \ms{83.21}{0.37} & \ms{96.77}{0.15} & \ms{96.99}{0.24} & \ms{46.20}{3.59} & \ms{49.39}{3.80} \\
      &  & \texttt{splc} & \msb{88.10}{0.44} & \msb{88.73}{0.35} & \msb{97.70}{0.35} & \msb{97.90}{0.30} & \msb{70.27}{1.97} & \msb{72.54}{1.57} \\
    \cmidrule(l){2-9}
    \multirow{4}{*}{FAIR Photos}
      & \multirow{2}{*}{SigLIP2} & \texttt{an} & \ms{82.67}{0.78} & \ms{82.96}{0.84} & \ms{84.29}{1.02} & \ms{84.53}{1.09} & \ms{55.37}{4.00} & \ms{56.48}{4.22} \\
      &  & \texttt{splc} & \ms{88.10}{1.24} & \ms{88.20}{1.26} & \ms{89.30}{1.28} & \ms{89.39}{1.30} & \ms{80.40}{3.86} & \ms{80.77}{3.73} \\
    \cmidrule(l){2-9}
      & \multirow{2}{*}{RAM++} & \texttt{an} & \ms{93.82}{0.50} & \ms{93.96}{0.49} & \ms{94.57}{0.35} & \ms{94.68}{0.36} & \ms{90.11}{1.70} & \ms{90.24}{1.87} \\
      &  & \texttt{splc} & \msb{95.16}{0.26} & \msb{95.26}{0.26} & \msb{95.72}{0.16} & \msb{95.83}{0.16} & \msb{94.06}{1.24} & \msb{94.18}{1.38} \\
    \bottomrule
  \end{tabular}
  \end{adjustbox}
  \caption{Zero-shot and fine-tuned tag prediction results on the three archives (mean $\pm$ std across five folds). Best value per column and archive in bold.}
  \label{tab:method-results}
\end{table}

\subsection{Results}
\label{sec:results}
Table~\ref{tab:method-results} reports the three zero-shot models and SigLIP2 and RAM++ fine-tuned with the \texttt{an} and \texttt{splc} losses on each archive, as mean and standard deviation over the five held-out folds, under exact and semantic matching.

\paragraph{Zero-shot.}
The zero-shot scores mainly reflect whether a model's tags use the archive's vocabulary.
RAM++ and Qwen3-VL produce tags from their own vocabularies.
Their \emph{concept recall} stays below 13\% on every archive under exact matching but rises to between 20\% and 29\% under semantic matching.
These models therefore often recognise the depicted content but name it differently.
In practice, their tags could be mapped to the archive's vocabulary by assigning each tag its most similar archival concept, which the semantic-match scores approximate.
SigLIP2 ranks the archive's own concepts and does not have this problem.
We thus compare the zero-shot models under semantic matching.
The \emph{concept recall} of RAM++ and Qwen3-VL varies little across archives, whereas that of SigLIP2 rises as the vocabulary shrinks.
SigLIP2 is the best model on all metrics on Sagarra and FAIR Photos, whose vocabularies are an order of magnitude smaller than that of GermanColonial.
On GermanColonial, RAM++ has the highest \emph{concept recall} and \emph{image hit rate} but the lowest \emph{vocabulary coverage}.
It can only output tags from its fixed tag list, and most of its correct tags (71\%) fall on the archive's 100 most frequent concepts.
Qwen3-VL has slightly lower \emph{concept recall} with half as many tags per image and covers more of the vocabulary.
\emph{Image hit rate} is about twice the \emph{concept recall} on GermanColonial but close to it on FAIR Photos, where most images have a single keyword.
SigLIP2 is thus the best zero-shot choice for small vocabularies and Qwen3-VL for large ones, although with testing on only three archives, this remains a hypothesis.
Even the best zero-shot model finds no correct keyword for almost half of the GermanColonial images.

\paragraph{Fine-tuning.}
The most consistent result is that \texttt{splc} scores higher than \texttt{an} on every metric and archive for both encoders, and RAM++ fine-tuned with \texttt{splc} is the best model throughout.
With either loss, fine-tuning improves \emph{concept recall} and \emph{image hit rate} over the zero-shot models on all three archives. On GermanColonial, the share of images without any correct keyword falls from almost half to less than 10\%.
For SigLIP2, naive fine-tuning comes at a cost: \emph{vocabulary coverage} falls well below that of zero-shot SigLIP2 on Sagarra and FAIR Photos and stays level on GermanColonial. For RAM++, this happens only on Sagarra.
\texttt{splc} removes this cost. For SigLIP2, it raises \emph{concept recall} by about five percentage points and restores \emph{vocabulary coverage} to the zero-shot level on Sagarra and FAIR Photos. On GermanColonial it raises coverage above the zero-shot level in every fold, although the size of the gain varies considerably between folds. For RAM++, the gains are smaller except on Sagarra, where coverage rises by over 20 percentage points.
PU fine-tuning thus combines the recall of fine-tuning with the vocabulary breadth of zero-shot ranking.
Although RAM++ has the lowest zero-shot \emph{vocabulary coverage}, it gives the best fine-tuned model.

\section{Conclusion}
\label{sec:conclusion}
In this paper, we have suggested fine-tuning of models for historical photo tagging using a positive-unlabelled (PU) loss that accounts for missing labels.
We evaluated three zero-shot models from different categories on three historical photo archives.
The zero-shot models performed poorly. Their scores depended mainly on whether their tags used the archive's vocabulary, and even the best model found no correct keyword for almost half of the images in the largest archive.
Fine-tuning on the archive's own keywords helped substantially, but naive fine-tuning could narrow the range of concepts predicted correctly. The PU loss avoided this and improved on naive fine-tuning for both image encoders.
Future work could map the tags of open-vocabulary models to the archive's vocabulary explicitly and fine-tune Qwen3-VL to test whether the gains from PU fine-tuning extend to generative models.

\bibliographystyle{splncs04}
\bibliography{references}
\end{document}